%% file: main.tex
\documentclass[conference]{IEEEtran}
\usepackage{times}

\usepackage[numbers,sort&compress]{natbib}
\usepackage{multicol}
\usepackage{amsmath,amssymb}
\usepackage{graphicx}
\usepackage{xcolor}
\usepackage{tikz}
\usetikzlibrary{arrows.meta,calc}
\usepackage{algorithm}
\usepackage[noend]{algpseudocode}
\usepackage[bookmarks=true]{hyperref}
\usepackage[capitalise,noabbrev]{cleveref}

\definecolor{cA}{HTML}{2E6FAC}
\definecolor{cB}{HTML}{D9772B}
\definecolor{cC}{HTML}{3C9A5B}
\definecolor{cD}{HTML}{B8443E}
\definecolor{cG}{HTML}{8C8C8C}

\newcommand{\pp}{\,pp}

\begin{document}

\title{Exploration through Splicing}


\author{
\authorblockN{Itay Hazan\authorrefmark{1} 
\qquad
Lior Wolf}
\authorblockA{\authorrefmark{1}\texttt{itay.hzn@gmail.com}}
Blavatnik School of Computer Science and AI \\
Tel Aviv University, Israel
}


\maketitle

\input{sections/abstract}

\IEEEpeerreviewmaketitle

\input{sections/intro}
\input{sections/related}
\input{sections/method}
\input{sections/experiments}
\input{sections/discussion}
\input{sections/conclusion}

\input{sections/statements}

\bibliographystyle{plainnat}
\bibliography{references}

\appendices
\input{sections/appendix}

\end{document}

%% file: sections/abstract.tex
\begin{abstract}
Generative robot policies and planners are fit to demonstrations, so sampling them mostly returns paths close to the ones they were shown, even when other valid paths would serve the task better.
We propose splicing, a training-free operator that cuts several sampled paths where they meet and joins the pieces into new paths that the model never sampled.
Splicing comes with a small algebra that keeps every joined path executable (matching poses, velocities and gripper states, and closing the residual gap at the seam), exact graph searches that select the fewest-step or the most-progress recombination, and a smoothing operator for the abrupt speed changes that seams introduce.
We apply the same operator to a vision-language-action model, a world-model planner and two diffusion planners.
On $\pi_{0.5}$ RoboCasa, the time-optimal splice with smoothing raises success by 5.6 percentage points (95\% CI $\pm$3.7) and shortens successful episodes by 31\%. On the giant PointMaze of OGBench, splicing the diffusion planner's own segments under its own score raises success by 11.3 points (95\% CI $\pm$5.5), and the gain persists when four times as many candidates are sampled. On arm motion planning among unseen obstacles, splicing 100 diffusion samples solves 13.3 points more problems than the best of the same samples (95\% CI $\pm$5.8) and loses none.
Because splicing acts on the path, it composes with methods that act on the timing of a path, such as training-free speed-up: splicing before a speed-up raises success by up to 8.5 points (95\% CI $\pm$3.8), against 5.9 for the speed-up alone, and shortens successful episodes by a further 15\% to 20\%.
Where the candidates differ little, as among the final elites of a world-model planner, the gains are smaller (up to 2.3 points, 95\% CI $\pm$2.2).
\end{abstract}

%% file: sections/intro.tex
\section{Introduction}
\label{sec:intro}

Diffusion and flow-matching~\citep{lipman2022flow} models now drive many robot policies and planners, from vision-language-action (VLA) models that emit chunks of end-effector commands~\citep{kim2024openvla,black2024pi0,intelligence2025pi05,zhao2023act} to planners that search the latent space of a learned world model~\citep{zhou2025dinowm,maes2026lewm} or compose short diffusion-generated segments into long plans~\citep{luo2025compdiffuser}.
Each is fit to a demonstration set, and its samples inherit that set's coverage: they concentrate on the routes, speeds, and grasps the demonstrators happened to use.
Valid paths that no demonstrator took, for example a shortcut between two demonstrated routes or a faster way through a familiar motion, receive little probability and are rarely sampled, even when the task would reward them.

The usual inference-time remedy is to sample more and select~\citep{kwok2025robomonkey,liu2025bid}.
Selection can only return paths the model already proposes, so its reach is bounded by the sampling distribution.
We ask whether a model's samples can be used as raw material instead: whether pieces of several sampled paths can be joined into a path that is valid for the robot, better under a chosen criterion, and absent from the samples.

Our answer is \emph{splicing}.
Two sampled paths start at the same state and, where they come close again, a new path can follow the first up to the meeting point and the second after it (\cref{fig:concept}).
With $M$ samples and many potential meeting points the set of recombinations grows combinatorially, and the cost is that of the $M$ samples.
The operator needs three ingredients to be useful on a robot.
First, a definition of a valid splice that keeps the joined path executable: poses, velocities and gripper states must agree at the seam, and the residual gap must be closed without exceeding the speeds the model itself produces.
Second, a search that finds the recombination that is best under an explicit criterion. We use exact graph searches for the fewest-step path (time) and the most-progress path (progress).
Third, a smoothing operator to prevent seams from changing speed abruptly.
We hypothesize that splicing can produce better routes, more so when samples differ in route or speed.

Splicing is not specific to VLAs: the elites of a cross-entropy-method (CEM) planner~\citep{rubinstein1999cem} over a world model, the segments of a compositional diffusion planner and the joint-space paths of a diffusion motion planner recombine the same way, under each planner's own objective.

In summary, our contributions are:
(i) splicing, a training-free operator that recombines sampled paths into valid paths outside the sampled set, with an algebra for valid seams, exact time- and progress-optimal searches over the recombinations, and a smoothing operator;
(ii) a single formulation that applies to VLA action chunks, CEM planners over world models, a compositional diffusion planner, and a diffusion motion planner;
(iii) a paired evaluation on a VLA, a world-model planner and two diffusion planners, in which splicing raises success on $\pi_{0.5}$ RoboCasa by 5.6 percentage points (pp) (95\% CI $\pm$3.7\pp), on the giant PointMaze by 11.3\pp{} (95\% CI $\pm$5.5\pp) and on arm motion planning among unseen obstacles by 13.3\pp{} (95\% CI $\pm$5.8\pp), and adds 4\% to 16\% to the compute of a VLA decision;
(iv) a composition with a training-free path-timing speed-up, in which splicing raises the speed-up's gain in success to up to 8.5\pp{} (95\% CI $\pm$3.8\pp) and shortens successful episodes by a further 15\% to 20\%.

%% file: sections/related.tex
\section{Related Work}
\label{sec:related}
Splicing draws on four lines of work: inference-time sampling for robot policies, trajectory stitching, planning with world models and methods that change how a path is executed.

\paragraph{Inference-time sampling for robot policies}
Best-of-$N$ sampling with a learned verifier improves VLAs~\citep{kwok2025robomonkey}, and Bidirectional Decoding selects among sampled chunks by their coherence with the previous chunk~\citep{liu2025bid}.
Real-time chunking~\citep{black2025rtc} and action coherence guidance modify the sampler itself.
All of these return a sample or a guided sample, whereas splicing returns paths that no single sample contains.

\paragraph{Trajectory stitching}
Offline reinforcement learning benchmarks test whether an agent can combine sub-trajectories of different demonstrations~\citep{park2025ogbench}.
Diffuser~\citep{janner2022diffuser} samples whole trajectories, and CompDiffuser~\citep{luo2025compdiffuser} stitches by composing diffusion-generated segments at training-defined boundaries and ranks complete compositions. We recombine its candidate segments at inference time under its own score.
Joining paths where they meet is close in spirit to motion graphs~\citep{kovar2002motiongraphs} and probabilistic roadmaps, which search a graph of clips or sampled configurations. Splicing builds that graph from a generative model's own samples and, unlike shortcutting~\citep{hauser2010shortcut}.

\paragraph{Planning with world models}
CEM~\citep{rubinstein1999cem} and MPPI plan over learned world models such as DINO-WM~\citep{zhou2025dinowm} and LeWM~\citep{maes2026lewm}.
Each refits a sampling distribution to its best candidates, whereas splicing instead recombines those candidates step by step.

\paragraph{Methods that act on a path}
Time-optimal path tracking computes the fastest feasible timing of a fixed path, SAIL executes imitation policies faster than their demonstrations~\citep{arachchige2025sail}, and PTS~\citep{chen2026pts} speeds up VLA execution without training by advancing along the planned path at a variable rate.
Because splicing produces a path, such methods can be applied to its output, and we demonstrate one such composition.

%% file: sections/method.tex
\section{Splicing}
\label{sec:method}
Splicing takes $M$ paths sampled from one model in the same state, joins them where they meet, and executes the best of the joined paths.
We define it for VLA action chunks: which joins are valid, the graph whose paths are all the recombinations, the searches over that graph, and a smoothing step.
We then carry the same construction to three planners.

\input{figures/fig_concept}

\subsection{Preliminaries}
\label{sec:prelim}
A flow-matching VLA such as $\pi_0$~\citep{black2024pi0} maps an observation $o$ to a chunk of $K$ actions $A=(a_1,\dots,a_K)$ by integrating a learned velocity field from Gaussian noise~\citep{lipman2022flow}. Different noise draws give different chunks, and batching samples $M>1$ chunks at roughly the cost of one.
The robot executes the first $h$ actions and calls the policy again.
In the benchmarks we use, each action $a_t=(\delta p_t,\delta r_t,g_t)$ holds an end-effector position displacement $\delta p_t$, an orientation displacement $\delta r_t$ and a gripper command $g_t$.
Sample $i$ of $M$ therefore defines a position path and an orientation path from the current pose,
\begin{equation}
P_i[t]=\sum_{s\le t}\delta p_{i,s},\qquad R_i[t]=\sum_{s\le t}\delta r_{i,s},
\label{eq:paths}
\end{equation}
which treats small orientation displacements as commuting.
Distances are measured in units of one typical action: $\tau_P$ ($\tau_R$) is the 90th percentile of the per-action position (orientation) displacement norms over the $M$ samples of the call.

\subsection{Recombination algebra}
\label{sec:algebra}
\paragraph{Valid splice}
A splice $(i,p,j,q)$ with $i\neq j$ follows sample $i$ up to action $p$ and continues with sample $j$ after action $q$.
Given a velocity factor $\nu\in(0,1]$ and a gripper window of $w$ actions, it is \emph{valid} when four conditions hold:
(i) the poses match, $\|P_i[p]-P_j[q]\|<\tau_P$ and $\|R_i[p]-R_j[q]\|<\tau_R$;
(ii) the velocities match, $\|\delta p_{i,p}-\delta p_{j,q}\|<\nu\tau_P$;
(iii) the gripper is in the same state, open or closed, at $a_{i,p}$ and $a_{j,q}$ and does not change within $w$ actions of either, so that no seam falls near a grasp or a release;
and (iv) the seam action defined below is no larger than the largest action of the samples, so that a seam cannot add speed the model never produced.
We allow $q\neq p$, so a splice can skip ahead or fall behind.

\paragraph{Seam}
At a valid splice the two paths differ by the gap $\Delta=(P_j[q]-P_i[p],\,R_j[q]-R_i[p])$.
The seam action $a_{j,q+1}+\Delta$ folds the gap into the first action taken from sample $j$, so the spliced chunk is $(a_{i,1},\dots,a_{i,p},\,a_{j,q+1}+\Delta,\,a_{j,q+2},\dots,a_{j,K})$, of $K+p-q$ actions, reaching $j$'s path exactly (\cref{fig:concept}).
A chunk shorter than the horizon ends early and triggers a replan.

\paragraph{Splice graph}
The splice graph $G=(V,E)$ has a node $(i,t)$ for every sample $i\le M$ and action index $t\le K$, standing for the pose $(P_i[t],R_i[t])$ that sample $i$ reaches with its action $t$. The nodes $(i,1)$ are the start nodes.
It has two kinds of edges, each executing one action $a_e$: a step edge $(i,t)\to(i,t+1)$ executes $a_{i,t+1}$, and for every valid splice $(i,p,j,q)$ a seam edge $(i,p)\to(j,q+1)$ executes the seam action.
Because a seam action lands exactly on $j$'s path, every node has the same pose on every path that enters it.
A path $(v_1,\dots,v_n)$ with $v_1=(i,1)$ executes $a_{i,1}$ and then the action of each of its edges, a chunk of $n$ actions. Every recombination with any number of seams is such a path, and the paths without seam edges are the samples themselves.

\subsection{Search over the recombinations}
\label{sec:search}
We select a recombination by an explicit criterion computed from the samples alone, as a search over $G$ with edge weights.
Let $\bar P=\frac{1}{M}\sum_i P_i$ be the samples' mean position path and $u=\bar P[h]/\|\bar P[h]\|$ the direction of its displacement over the executed horizon.
Each edge $e$ carries a unit length, one action, and a \emph{progress} $u^\top\delta p_e$, the displacement of its action along $u$.
The progress of a path is the summed progress of its actions, $u^\top P$ at the pose of its last node.
We search this graph in two ways, one per criterion.
\paragraph{BFS}
If the criterion is time, the best path is the one that reaches a target progress in the fewest actions, and breadth-first search (BFS) finds it.
The target is the samples' mean final progress, $\rho^\star=u^\top\bar P[K]$, and the goal nodes are those whose pose has progress at least $\rho^\star$.
The time-optimal recombination is the path from a start node to a goal node with the fewest edges, which BFS returns. The chunk continues along the sample of its last node.
\paragraph{Dynamic Programming (DP)}
If the criterion is progress, the best path advances furthest along $u$ within the executed horizon, and dynamic programming (DP) finds it.
The progress-optimal recombination is the $h$-action path from a start node with the largest progress, which DP over the layers of $G$ returns.
Both searches are exact and cost milliseconds.

\subsection{Smoothing}
\label{sec:smoothing}
Seams might change speed abruptly.
We replace the position and orientation paths $P$ of the selected chunk by the Whittaker smoother~\citep{whittaker1922graduation} $Q$ which minimizes
\begin{equation}
\arg\min_{Q}\ \|Q-P\|^2+\mu\,\|D_2Q\|^2=(I+\mu D_2^\top D_2)^{-1}P,
\label{eq:smooth}
\end{equation}
where $D_2$ takes second differences, the start is pinned and the end is free, and recover the actions as differences of $Q$.
Constant-velocity paths are unchanged, and $\mu$ sets the strength.

\subsection{Splicing a planner's candidates}
\label{sec:planners}
Planners also produce many candidate paths and keep only one.
For each planner below, we define the graph of its candidates' pieces and search it under the planner's own score.
\paragraph{CEM over a world model}
A CEM planner over a learned world model samples action sequences of $T$ steps, rolls each out in the model's latent space, scores it by the distance of its latents to the embedding of the goal, and refits its sampling distribution to the $J$ best sequences, the elites.
After its last iteration, it executes the mean of the final elites.
We splice the final elites instead.
Elite $k$ comes with its latent rollout $e_k[t]$ and the planner's score $d_k[t]$, the distance of $e_k[t]$ to the goal embedding.
A recombined plan $\pi=(\pi_1,\dots,\pi_T)$ takes the action of elite $\pi_t$ at step $t$.
Its graph has a node $(k,t)$ per elite and step and an edge from every node at step $t-1$ to every node at step $t$.
Switching from elite $i$ to elite $j$ applies $j$'s action to $i$'s state, so the edge charges the mismatch $m_t(i,j)=\|e_i[t-1]-e_j[t-1]\|^2$, and we select
\begin{equation}
\pi^\star=\arg\min_{\pi}\ \sum_{t}c\big(\pi_t,t\big)+\lambda\sum_{t}m_t(\pi_{t-1},\pi_t)
\label{eq:viterbi}
\end{equation}
exactly by the Viterbi algorithm in $O(TJ^2)$, with scores and mismatches normalized by their means.
The node cost $c$ is the planner's own score $d_k[t]$ for the splice objective, the negative per-step progress $d_k[t-1]-d_k[t]$ for progress, and the indicator that $e_k[t]$ is outside the goal ball for time.
The world model then re-scores the recombined plan on a real rollout, and the planner executes the cheapest of the plan and the elites, so a poor recombination cannot replace a better elite.
\paragraph{Compositional diffusion planner}
CompDiffuser~\citep{luo2025compdiffuser} samples $N$ composed plans, each a chain of $S$ overlapping segments, ranks them by how well consecutive segments agree on their overlaps (the mean squared error), and executes the blend of the best ones.
We instead select one sampled segment per stage, across plans, by dynamic programming that minimizes the same summed overlap error, and blend the result with CompDiffuser's own blender.
The splice is therefore optimal under the planner's own score, over a set that contains every sampled plan.
\paragraph{Diffusion motion planner}
MPD~\citep{carvalho2025mpd} samples $N$ joint-space paths of a robot arm between a start and a goal configuration, and the best of them is the shortest one that is collision-free.
Because the configuration is the full state of a quasi-static arm, two paths can be joined wherever they pass near the same configuration, at any time index.
The splice graph has a node per collision-free waypoint, step edges along each sample and seam edges between waypoints of different samples within a tolerance, measured in typical steps as for VLAs. An edge is kept only if its straight joint-space segment is collision-free, and Dijkstra's algorithm returns the shortest path from start to goal.

%% file: figures/fig_concept.tex
\begin{figure}[t]
\centering
\begin{tikzpicture}[>=Stealth, x=0.78cm, y=0.70cm]
  \draw[cD, thick] plot coordinates {(0.000,0.000) (0.156,0.104) (0.313,0.210) (0.475,0.319) (0.636,0.427) (0.801,0.539) (0.964,0.649) (1.132,0.763) (1.298,0.874) (1.468,0.989) (1.635,1.101) (1.807,1.215) (1.976,1.327) (2.150,1.442) (2.320,1.553) (2.494,1.666) (2.665,1.775) (2.841,1.886) (3.012,1.994) (3.188,2.103) (3.359,2.207) (3.535,2.312) (3.706,2.413) (3.881,2.515) (4.052,2.612) (4.223,2.706) (4.397,2.800) (4.566,2.889) (4.739,2.978) (4.906,3.061) (5.077,3.143) (5.243,3.220) (5.412,3.294) (5.576,3.364) (5.742,3.431) (5.904,3.492) (6.067,3.550) (6.225,3.603) (6.386,3.652) (6.541,3.695) (6.698,3.734) (6.849,3.768) (7.002,3.796) (7.150,3.819) (7.298,3.836) (7.441,3.847) (7.585,3.852) (7.723,3.851) (7.859,3.843) (7.996,3.829) (8.126,3.809) (8.257,3.780) (8.382,3.746) (8.507,3.704) (8.626,3.655) (8.744,3.597) (8.857,3.533) (8.969,3.459) (9.074,3.379) (9.179,3.289) (9.278,3.192) (9.375,3.084) (9.467,2.970) (9.556,2.845) (9.640,2.713) (9.721,2.568) (9.796,2.418) (9.869,2.254) (9.936,2.084) (10.000,1.900)};
  \draw[cA, thick] plot coordinates {(0.000,0.000) (-0.049,0.046) (-0.095,0.093) (-0.137,0.141) (-0.178,0.190) (-0.214,0.240) (-0.249,0.291) (-0.280,0.343) (-0.308,0.395) (-0.334,0.448) (-0.357,0.502) (-0.377,0.557) (-0.394,0.611) (-0.408,0.666) (-0.420,0.721) (-0.429,0.777) (-0.435,0.832) (-0.439,0.888) (-0.441,0.943) (-0.439,0.999) (-0.435,1.055) (-0.429,1.110) (-0.420,1.165) (-0.409,1.219) (-0.395,1.274) (-0.380,1.328) (-0.361,1.381) (-0.341,1.434) (-0.318,1.486) (-0.293,1.537) (-0.265,1.588) (-0.235,1.638) (-0.204,1.687) (-0.169,1.735) (-0.134,1.781) (-0.095,1.827) (-0.055,1.871) (-0.013,1.915) (0.031,1.956) (0.078,1.997) (0.126,2.036) (0.176,2.073) (0.228,2.109) (0.281,2.142) (0.337,2.175) (0.394,2.205) (0.454,2.234) (0.514,2.260) (0.577,2.285) (0.641,2.307) (0.708,2.328) (0.776,2.346) (0.844,2.361) (0.916,2.375) (0.987,2.386) (1.062,2.394) (1.136,2.400) (1.214,2.403) (1.291,2.404) (1.371,2.401) (1.589,2.389) (1.876,2.372) (2.169,2.355) (2.456,2.339) (2.748,2.322) (3.035,2.305) (3.328,2.288) (3.615,2.271) (3.907,2.254) (4.194,2.238) (4.487,2.221) (4.779,2.204) (5.066,2.187) (5.359,2.170) (5.645,2.153) (5.938,2.136) (6.225,2.119) (6.518,2.102) (6.804,2.086) (7.097,2.069) (7.390,2.052) (7.676,2.035) (7.969,2.018) (8.256,2.001) (8.548,1.984) (8.835,1.968) (9.128,1.951) (9.415,1.934) (9.707,1.917) (10.000,1.900)};
  \foreach \x/\y in {1.241/0.836, 2.488/1.662, 3.762/2.446, 5.083/3.146, 6.479/3.679, 7.958/3.834, 9.276/3.194} \fill[cD] (\x,\y) circle (1.7pt);
  \foreach \x/\y in {-0.355/1.399, 0.782/2.347, 2.316/2.347, 3.852/2.257, 5.389/2.168, 6.926/2.079, 8.463/1.989} \fill[cA] (\x,\y) circle (1.7pt);
  \draw[cC, very thick, opacity=0.85] plot coordinates {(0.050,-0.075) (0.108,-0.036) (0.169,0.005) (0.231,0.046) (0.290,0.086) (0.352,0.128) (0.415,0.170) (0.474,0.209) (0.537,0.252) (0.600,0.295) (0.660,0.335) (0.724,0.378) (0.788,0.421) (0.852,0.465) (0.912,0.506) (0.977,0.549) (1.041,0.593) (1.102,0.634) (1.167,0.678) (1.233,0.722) (1.294,0.763) (1.359,0.807) (1.425,0.852) (1.487,0.893) (1.553,0.937) (1.619,0.982) (1.685,1.026) (1.748,1.068) (1.814,1.112) (1.881,1.156) (1.943,1.198) (2.010,1.242) (2.077,1.286) (2.140,1.327) (2.207,1.371) (2.274,1.415) (2.337,1.457) (2.404,1.500) (2.472,1.544) (2.537,1.586)};
  \draw[cC, line width=3pt, opacity=0.85] (2.538,1.586) -- (3.852,2.177);
  \draw[cC, very thick, opacity=0.85, -{Stealth[length=2.5mm]}] (3.852,2.177) -- (9.880,1.820);
  \fill (0,0) circle (2.2pt) node[below, font=\footnotesize] {current pose};
  \fill (10,1.9) circle (2.2pt);
  \draw[{Stealth[length=1.5mm]}-{Stealth[length=1.5mm]}, thick] (2.47,1.74) -- (2.33,2.27);
  \node[font=\footnotesize, anchor=east] at (2.40,1.98) {$\Delta$};
  \node[cD, font=\scriptsize, anchor=north west] at (2.50,1.62) {$P_i[p]$};
  \node[cA, font=\scriptsize, anchor=south] at (2.25,2.38) {$P_j[q]$};
  \node[cD, anchor=north, font=\footnotesize] at (6.5,3.55) {sample $i$};
  \node[cA, anchor=south, font=\footnotesize] at (0.2,2.45) {sample $j$};
  \draw[cC, -{Stealth[length=2mm]}] (4.6,1.2) -- (3.35,1.95);
  \node[cC, anchor=north west, font=\footnotesize, align=left] at (4.6,1.5) {seam edge: the gap $\Delta$ is folded\\into the first action taken from $j$};
  \node[cC, anchor=north west, font=\footnotesize, align=left] at (4.6,0.45) {splice: $i$ up to action $p$,\\then $j$ after action $q$};
\end{tikzpicture}
\caption{Splicing. Two chunks sampled in one state are read as displacement paths from the current pose (dots: actions). Where action $p$ of sample $i$ comes within one typical action of action $q$ of sample $j$, with matching velocity and gripper state, a splice follows $i$ up to $p$ and $j$ after $q$, and its seam edge folds the gap $\Delta$ into its first action from $j$. The splice reaches the samples' common end in fewer actions than either, and neither sample contains it.}
\label{fig:concept}
\end{figure}
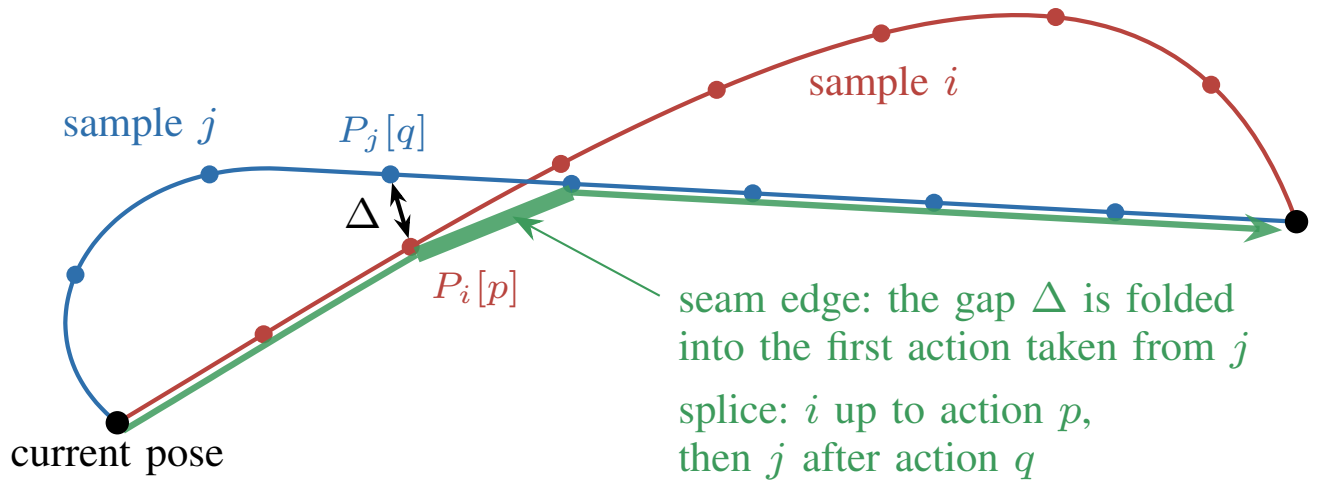

%% file: sections/experiments.tex
\section{Experiments}
\label{sec:experiments}

All experiments are in simulation.
Every comparison is paired: the method and the unmodified model run the same tasks, seeds and initial states, and we report the difference in success rate in percentage points with a 95\% interval, $\pm1.96\sqrt{w+l}/n$ over $n$ pairs of which $w$ are won and $l$ lost, and an exact sign test on the discordant pairs.

\input{figures/tab_vla}

\subsection{Vision-language-action model}
\label{sec:exp-vla}
We splice $M{=}4$ chunks per call of $\pi_{0.5}$~\citep{intelligence2025pi05} on 13 RoboCasa kitchen tasks~\citep{nasiriany2024robocasa}, executing $h{=}10$ actions per call (\cref{tab:vla}).
The public checkpoint predicts chunks of $K{=}50$ actions with 10 denoising steps, and the $M$ samples are drawn in one batched call.
Each task runs 20 episodes for each of 3 seeds, 780 episodes per method, with its time limit doubled. Splicing uses $\nu{=}0.5$ and $w{=}3$ throughout.
Every DP and BFS variant raises the success rate and shortens successful episodes, by 28\% to 36\%: the time-optimal splice with light smoothing gains 5.6\pp{} (95\% CI $\pm$3.7\pp, $p{=}0.003$) and shortens successful episodes by 31\%, and the progress-optimal splice with stronger smoothing gains 4.6\pp{} (95\% CI $\pm$3.9\pp, $p{=}0.024$).
Averaging does not help (mean of 16: $+0.1$\pp, 95\% CI $\pm$3.4\pp), so the gain does not come from regressing toward the policy's mean.
From only 4 samples, splicing matches the best of 16 samples ($+5.6$\pp{} against $+5.8$\pp{} by progress and $+5.0$\pp{} by time, each with a 95\% CI of $\pm$3.7\pp) at a lower cost: 263\,ms per decision on one A100 GPU, against 326\,ms for the best of 16 and 244\,ms for the policy.
Enforcing coherence with the previous chunk hurts: BID~\citep{liu2025bid} loses 10.1\pp{} (95\% CI $\pm$3.7\pp) and synchronous RTC~\citep{black2025rtc} 27.8\pp{} (95\% CI $\pm$4.3\pp).

\subsection{Composition with path-timing methods}
\label{sec:exp-composition}
\input{figures/tab_composition}
Because splicing outputs a path, it composes with any method that acts on how a path is executed.
We demonstrate this with a training-free speed-up, an approximation of the time layer of PTS~\citep{chen2026pts}, which advances along the selected chunk 1.5 actions per control step, and one action per step for 12 steps after a gripper change.
The speed-up alone raises success by 5.9\pp{} (95\% CI $\pm$3.7\pp) and shortens successful episodes by 35\% (\cref{tab:composition}).
Splicing before it increases the gain further: the compositions raise success by 6.8 to 8.5\pp{} over the policy (95\% CI $\pm$3.7\pp{} to $\pm$4.0\pp), all with $p<0.05$, and the point estimates rise over the speed-up alone by $+0.9$\pp{} (95\% CI $\pm$3.7\pp) to $+2.6$\pp{} (95\% CI $\pm$3.6\pp).
The time gains compose: successful episodes shorten by another 15\% to 20\% against the speed-up alone and 41\% to 44\% against the policy, at 274 to 283\,ms per decision.

\subsection{World-model planner}
\label{sec:exp-wm}
\input{figures/tab_wm}
We splice the final elites of the CEM planner over the LeWM world model~\citep{maes2026lewm} on Push-T (\cref{tab:wm}), which plans with 300 samples, 30 iterations and 30 elites over 5 blocks of 5 actions.
The best candidate executes the lowest-scoring elite, random switches change elite at each step with probability 0.5, the exact splices solve \cref{eq:viterbi}, and compute-matched CEM runs one extra iteration.
Every splice raises success, and the splice with random switches significantly, by 2.3\pp{} (95\% CI $\pm$2.2\pp). The exact splices raise the point estimate by 1.3 to 2.0\pp{} (95\% CI $\pm$2.8\pp{} to $\pm$3.0\pp), more than the best elite ($+0.7$\pp) and more than an extra CEM iteration of the same compute ($+1.2$\pp).
These gains cost no time: on episodes both solve, every splice stays within 1\% of the unmodified planner's 24.9 steps (95\% CI at most $\pm$2.1\%).
The gains are smaller than on the VLA because CEM concentrates its final elites around one solution, leaving fewer routes to recombine.

\subsection{Compositional diffusion planner}
\label{sec:exp-compdiffuser}
\input{figures/tab_compdiffuser}
\input{figures/tab_mpd}
We splice the sampled segments of CompDiffuser~\citep{luo2025compdiffuser} on the giant PointMaze and AntMaze of OGBench~\citep{park2025ogbench}, against its published pick of the best-ranked of 40 composed plans (\cref{tab:compdiffuser}).
We also run CompDiffuser's control that executes a random top-ranked plan, a splice of the top-ranked plans only, and both arms with 160 plans. Every arm uses the released planners, DDIM sampling with 50 steps and adaptive replanning, with 100 problems per seed.
On PointMaze, splicing under the planner's own score raises success by 11.3\pp{} over 300 problems (95\% CI $\pm$5.5\pp, $p<10^{-4}$), with 53 problems won and 19 lost.
The gain comes from segments of lower-ranked plans, as the splice of the top-ranked plans alone stays at the level of the published pick ($+0.3$\pp, 95\% CI $\pm$5.8\pp).
Nor is it an effect of a small candidate set: sampling four times as many plans raises the published pick by 16.0\pp{} (95\% CI $\pm$5.8\pp), and splicing those plans adds a further 8.0\pp{} (95\% CI $\pm$4.4\pp, $p<10^{-3}$).
\Cref{fig:maze} shows a problem on which the top-ranked plan stalls and the splice of the same samples reaches the goal.
On AntMaze, where a learned inverse-dynamics model executes each plan on an 8-joint quadruped, splicing raises success from 66.5\% to 69.2\% over 600 problems ($+2.7$\pp, 95\% CI $\pm$5.1\pp, 130 won and 114 lost) and adds 2.2\pp{} over the pick of 160 plans (95\% CI $\pm$5.0\pp). Splicing 160 plans raises success by 9.5\pp{} over the published pick (95\% CI $\pm$5.1\pp, $p<10^{-3}$).

\input{figures/fig_maze}

\subsection{Diffusion motion planner}
\label{sec:exp-mpd}
We run MPD~\citep{carvalho2025mpd} on a Franka Panda arm in a warehouse scene of shelves, with a diffusion model trained on collision-free demonstrations.
We evaluate 150 start and goal pairs of its validation set with the learned prior alone and with MPD's cost guidance, in the training scene and with unseen added obstacles, and judge both arms by the same check: a path of 128 waypoints is valid when every waypoint is inside the joint limits and every segment is collision-free at 9 evenly spaced points.
Splicing pays most where the samples are individually poor (\cref{tab:mpd}): with the unguided prior among unseen obstacles, where only 14.9\% of the samples pass the check, the splice of 100 samples solves 80.7\% of the problems against 67.3\% for the best of the same samples ($+13.3$\pp, 95\% CI $\pm$5.8\pp, $p<10^{-5}$), and the gain grows with $N$. Even with guidance in the training scene, where the best sample already solves 97\% to 100\% of the problems, splicing adds up to 1.3\pp.
Splicing loses no problem in any setting or at any tolerance, uses 1.0 to 2.1 seams per path on average, and its paths are up to 3.5\% shorter on problems both solve.
A seam edge is a straight joint-space segment between two samples of up to 10 typical steps, collision-checked like any other. At 1 and 3 steps the gains reach 0.7 and 2.7\pp.

%% file: figures/tab_vla.tex
\begin{table}[t]
\centering
\caption{Splicing the action chunks of $\pi_{0.5}$ on RoboCasa (780 paired episodes per row). $\Delta$: change in success rate against the unmodified policy (pp, 95\% CI); W/L: episodes only the method solves / only the policy solves; time: change in episode length on episodes both solve; ms: median wall-clock of one decision on one A100 GPU and its ratio to the policy. $^*$: $p<0.05$, exact sign test. $^\dagger$: implemented with one model call per sample, which sets its wall-clock. Bold: best; underline: second best.}
\label{tab:vla}
\setlength{\tabcolsep}{1.5pt}
\footnotesize
\begin{tabular}{lcccc}
\hline
Method & $\Delta$ success & W/L & time & ms ($\times$) \\
\hline
Unmodified policy (52.2\%) & & & & 244 \\
\hline
Mean of 2 & $-1.9\pm3.5$ & 88/103 & $-2\%$ & 254 (1.04) \\
Mean of 16 & $+0.1\pm3.4$ & 91/90 & $-5\%$ & 324 (1.33) \\
Mean of 4$^\dagger$ & $-0.8\pm3.5$ & 92/98 & $-2\%$ & 844 (3.46) \\
Mean of 8$^\dagger$ & $-1.0\pm3.3$ & 84/92 & $+1\%$ & 1,646 (6.74) \\
Mean with seam splices$^\dagger$ & $-6.4^*\pm3.5$ & 70/120 & $+4\%$ & 849 (3.47) \\
Random one of 4 & $-2.2\pm3.6$ & 94/111 & $-3\%$ & 250 (1.02) \\
Best of 16, progress & $\mathbf{+5.8^*\pm3.7}$ & 128/83 & $\mathbf{-37\%}$ & 326 (1.33) \\
Best of 16, time & $+5.0^*\pm3.7$ & 127/88 & $-29\%$ & 326 (1.33) \\
BID, 16 samples & $-10.1^*\pm3.7$ & 66/145 & $-4\%$ & 341 (1.40) \\
Synchronous RTC & $-27.8^*\pm4.3$ & 41/258 & $-28\%$ & 599 (2.45) \\
\hline
\multicolumn{5}{l}{\emph{Splicing, $M{=}4$ samples}} \\
DP (progress) & $+3.5\pm3.9$ & 131/104 & \underline{$-36\%$} & 261 (1.07) \\
BFS (time) & $+2.9\pm3.8$ & 124/101 & $-28\%$ & 255 (1.04) \\
DP + smooth, $\mu{=}1$ & $+3.7\pm3.7$ & 125/96 & $-32\%$ & 265 (1.08) \\
DP + smooth, $\mu{=}4$ & $+4.6^*\pm3.9$ & 138/102 & $-30\%$ & 283 (1.16) \\
BFS + smooth, $\mu{=}1$ & \underline{$+5.6^*\pm3.7$} & 129/85 & $-31\%$ & 263 (1.08) \\
BFS + smooth, $\mu{=}4$ & $+1.7\pm3.8$ & 121/108 & $-28\%$ & 256 (1.05) \\
\hline
\end{tabular}
\end{table}

%% file: figures/tab_composition.tex
\begin{table}[t]
\centering
\caption{Splicing composed with a speed-up that acts on the timing of a path ($\pi_{0.5}$ RoboCasa, $M{=}4$, 780 paired episodes per row). Each composed method splices first and then executes the PTS-style speed-up; \cref{tab:vla} gives each splice alone. Change in success rate (pp, 95\% CI) and in episode length on episodes both solve, against the unmodified policy and against the speed-up alone; ms: median wall-clock of one decision on one A100 GPU and its ratio to the policy (244\,ms). $^*$: $p<0.05$. Bold: best; underline: second best.}
\label{tab:composition}
\setlength{\tabcolsep}{1pt}
\footnotesize
\begin{tabular}{lccccc}
\hline
 & \multicolumn{2}{c}{success vs.} & \multicolumn{2}{c}{time vs.} & \\
Method & policy & speed-up & policy & speed-up & ms ($\times$) \\
\hline
PTS-style alone & $+5.9^*\pm3.7$ & & $-35\%$ & & 261 (1.07) \\
\hline
\multicolumn{6}{l}{\emph{Splice, then PTS-style}} \\
BFS & $+7.4^*\pm3.8$ & $+1.5\pm3.7$ & $\mathbf{-44\%}$ & \underline{$-19\%$} & 278 (1.14) \\
BFS + smooth $\mu{=}1$ & \underline{$+7.7^*\pm3.8$} & \underline{$+1.8\pm3.6$} & $-42\%$ & $-17\%$ & 274 (1.12) \\
BFS + smooth $\mu{=}4$ & \underline{$+7.7^*\pm3.7$} & \underline{$+1.8\pm3.6$} & $-42\%$ & $-15\%$ & 275 (1.12) \\
DP & $+7.2^*\pm4.0$ & $+1.3\pm3.6$ & \underline{$-43\%$} & $-18\%$ & 283 (1.16) \\
DP + smooth $\mu{=}1$ & $\mathbf{+8.5^*\pm3.8}$ & $\mathbf{+2.6\pm3.6}$ & $-42\%$ & $-17\%$ & 282 (1.16) \\
DP + smooth $\mu{=}4$ & $+6.8^*\pm3.8$ & $+0.9\pm3.7$ & $-41\%$ & $\mathbf{-20\%}$ & 282 (1.16) \\
\hline
\end{tabular}
\end{table}

%% file: figures/tab_wm.tex
\begin{table}[t]
\centering
\caption{Splicing the final CEM elites over the LeWM world model. Push-T: change in success rate against the unmodified planner (83.8\%; pp, 95\% interval over 12 seeds of 50 episodes, 24 seeds for the best candidate and random switches), and change in episode length on episodes both solve. $^*$: the interval excludes zero. Bold: best; underline: second best.}
\label{tab:wm}
\setlength{\tabcolsep}{3pt}
\footnotesize
\begin{tabular}{lcc}
\hline
Method & $\Delta$ success & time \\
\hline
Unmodified planner ($83.8\%$) & & 24.9 steps \\
\hline
Best candidate (planner's score) & $+0.7\pm1.6$ & \underline{$+0.4\%$} \\
Splice, random switches & $\mathbf{+2.3^*\pm2.2}$ & \underline{$+0.4\%$} \\
Splice, planner's score & $+1.3\pm2.9$ & $+0.8\%$ \\
DP (progress), planner's rollouts & $+1.5\pm2.8$ & $+0.9\%$ \\
BFS (time), planner's rollouts & \underline{$+2.0\pm3.0$} & $+0.6\%$ \\
CEM, compute-matched iterations & $+1.2\pm3.7$ & $\mathbf{-1.3\%}$ \\
MPPI & $-17.8^*\pm4.2$ & $+3.0\%$ \\
\hline
\end{tabular}
\end{table}

%% file: figures/tab_compdiffuser.tex
\begin{table}[t]
\centering
\caption{Splicing the segments of CompDiffuser on the giant mazes of OGBench (PointMaze: 300 problems; AntMaze: 600). Change in success rate against the published pick of 40 composed plans (pp, 95\% CI), with its success rate in the header; the last row compares the two arms with 160 plans. $^*$: $p<0.05$, exact sign test. Bold: best; underline: second best.}
\label{tab:compdiffuser}
\setlength{\tabcolsep}{2pt}
\footnotesize
\begin{tabular}{lcc}
\hline
Method & PointMaze (71.3\%) & AntMaze (66.5\%) \\
\hline
Random one of the top plans & $-23.3^*\pm7.3$ & $-14.8^*\pm5.2$ \\
Splice, planner's score & $+11.3^*\pm5.5$ & $+2.7\pm5.1$ \\
Splice, top-ranked plans only & $+0.3\pm5.8$ & $+0.2\pm5.1$ \\
\hline
Published pick of 160 & \underline{$+16.0^*\pm5.8$} & \underline{$+7.3^*\pm5.0$} \\
Splice of 160, planner's score & $\mathbf{+24.0^*\pm5.8}$ & $\mathbf{+9.5^*\pm5.1}$ \\
\hline
Splice of 160 vs.\ pick of 160 & $+8.0^*\pm4.4$ & $+2.2\pm5.0$ \\
\hline
\end{tabular}
\end{table}

%% file: figures/tab_mpd.tex
\begin{table*}[t]
\centering
\caption{Splicing the samples of a diffusion motion planner (MPD, Franka Panda, 150 problems per row). Share of problems solved by a collision-free path for the best of the first $N$ samples $\to$ their splice (\%), and the change (pp, 95\% CI), at a seam tolerance of 10 typical steps. ``Prior'': MPD's learned prior alone; ``guided'': with its cost guidance; ``obstacles'': objects added to the scene, unseen in training. $^*$: $p<0.05$, exact sign test. No problem is lost in any cell. Bold: best; underline: second best.}
\label{tab:mpd}
\setlength{\tabcolsep}{3pt}
\footnotesize
\begin{tabular}{lcccc}
\hline
Sampler, scene & $N{=}4$ & $N{=}10$ & $N{=}25$ & $N{=}100$ \\
\hline
Prior, obstacles & $36.0\to40.0$, $\mathbf{+4.0^*\pm3.2}$ & $44.0\to52.0$, $\mathbf{+8.0^*\pm4.5}$ & $56.0\to68.7$, $\mathbf{+12.7^*\pm5.7}$ & $67.3\to80.7$, $\mathbf{+13.3^*\pm5.8}$ \\
Prior, base & $74.7\to76.0$, \underline{$+1.3\pm1.8$} & $84.0\to88.0$, $+4.0^*\pm3.2$ & $91.3\to94.0$, $+2.7\pm2.6$ & $96.0\to100$, \underline{$+4.0^*\pm3.2$} \\
Guided, obstacles & $79.3\to83.3$, $\mathbf{+4.0^*\pm3.2}$ & $91.3\to96.7$, \underline{$+5.3^*\pm3.7$} & $96.0\to100$, \underline{$+4.0^*\pm3.2$} & $98.7\to100$, $+1.3\pm1.8$ \\
Guided, base & $96.7\to98.0$, \underline{$+1.3\pm1.8$} & $98.7\to100$, $+1.3\pm1.8$ & $98.7\to99.3$, $+0.7\pm1.3$ & $100\to100$, $+0.0$ \\
\hline
\end{tabular}
\end{table*}

%% file: figures/fig_maze.tex
\begin{figure}[t]
\centering
\includegraphics[width=\columnwidth]{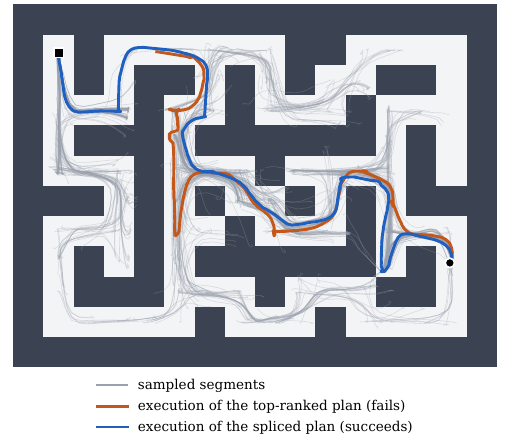}
\caption{One giant-maze problem with 40 sampled plans. Start: circle; goal: square. Gray: segments sampled by the planner. Orange: the execution of CompDiffuser's top-ranked plan, which never reaches the goal. Blue: the execution of the splice of the same samples under the planner's own score, which reaches the goal at step 923 of 1,000.}
\label{fig:maze}
\end{figure}

%% file: sections/discussion.tex
\section{Discussion and Limitations}
\label{sec:discussion}
We close with what the results say about where splicing adds value, where it adds less, and what they leave open.

\paragraph{What splicing adds}
Splicing turns a handful of samples into a large set of executable paths, and an explicit criterion picks one the model did not sample.
Where the samples differ in route or speed, as on RoboCasa, in the giant PointMaze and around unseen obstacles, splicing reaches paths that are faster or succeed where every sample fails.
The criterion matters: selecting among recombinations helps, while averaging them loses 6.4\pp{} (95\% CI $\pm$3.5\pp).

\input{sections/discussion_failure}

\paragraph{Scope}
Our VLA experiments use displacement actions, for which a chunk defines a path by summation. The motion-planning results show that joint-space paths splice as well once the configuration is the full state, and extending the algebra to absolute VLA actions is the most direct generalization.
All results are in simulation, and a real-robot evaluation is the next experiment this work calls for. 

%% file: sections/discussion_failure.tex
\paragraph{Where splicing helps least}
Splicing needs samples that differ: the final elites of CEM differ little, so their recombinations gain only up to 2.3\pp.
On AntMaze, failures of the inverse-dynamics model that executes the plans add noise to a gain of 2 to 3\pp.

%% file: sections/conclusion.tex
\section{Conclusion}
\label{sec:conclusion}
Splicing recombines a model's own samples into valid paths it never sampled and selects among them by exact graph search.
It applies to VLA action chunks, world-model elites, diffusion-planner segments and arm motion paths, needs no training, and composes with path-timing methods.
It helps most where samples differ in route and speed, and predicting when they do is a question left open.

%% file: sections/statements.tex
\section*{Acknowledgments}
This work was supported by a Tel Aviv University Center for AI and Data Science (TAD) grant and by the Blavatnik Family foundation. This research was also supported by the Ministry of Innovation, Science \& Technology, Israel (1001576154) and the Michael J. Fox Foundation (MJFF-022407).
The contribution of IH is part of a PhD thesis research conducted at Tel Aviv University.
IH is supported by the TAD Excellence Program for Doctoral Students in Artificial Intelligence and Data Science 2026-2027.

%% file: sections/appendix.tex

\section{Experimental details}
\label{app:setup}
This appendix gives the settings of every experiment in \cref{sec:experiments}, one benchmark per paragraph.
\paragraph{VLA}
We use the public checkpoint \texttt{lerobot/pi05\_robocasa}, which predicts chunks of $K{=}50$ actions with 10 denoising steps; every method executes $h{=}10$ actions per call.
RoboCasa uses 13 kitchen tasks (CloseBlenderLid, CloseFridge, CloseToasterOvenDoor, NavigateKitchen, OpenCabinet, OpenDrawer, OpenStandMixerHead, PickPlaceCounterToCabinet, PickPlaceDrawerToCounter, SlideDishwasherRack, TurnOffStove, TurnOnElectricKettle, TurnOnSinkFaucet) in the target split, 20 episodes per task and seeds 0 to 2 (780 episodes per method), with each task's registered time limit doubled (600 to 1,400 control steps at 20\,Hz).
A method and the unmodified policy run the same tasks, seeds and initial states, which makes episodes paired.

\paragraph{Splicing}
$M{=}4$ unless stated otherwise, drawn in one batched call sharing the observation prefix.
The pose tolerances $\tau_P$, $\tau_R$ are one typical action (\cref{sec:prelim}), the velocity factor is $\nu{=}0.5$ and the gripper window is $w{=}3$ actions.
DP optimizes progress over the $h{=}10$ executed actions; with the speed-up, the searches cover the 15 planned actions that one call executes.
Smoothing acts on the whole chunk ($\mu\in\{1,4\}$).

\paragraph{Baselines}
BID uses the decay $\rho{=}0.5$ and the 3 most backward-coherent samples as its positive set.
Synchronous RTC uses guided inpainting with a linear prefix schedule, a maximum guidance weight of 10, an execution horizon of 10 and vector-Jacobian-product guidance.

\paragraph{Speed-up}
The PTS-style speed-up replays the selected chunk along its own path at 1.5 planned actions per control step, and at one action per step for the 12 control steps after an executed gripper change, shortening a step only where a command would exceed the action bound.
It approximates the time layer of PTS~\citep{chen2026pts} without its latency cap.

\paragraph{World-model planner}
LeWM~\citep{maes2026lewm} plans with CEM over 300 samples, 30 iterations and 30 elites, a horizon of 5 action blocks of 5 steps, all executed before replanning, on Push-T with the released checkpoint; 50 episodes per seed, 12 seeds (24 for the best-candidate and random-switch arms).
The splice with random switches builds 300 candidates from the final elites, switching elite at each step with probability 0.5; the exact splices use $\lambda{=}1$ in \cref{eq:viterbi}.
The compute-matched CEM runs 31 iterations, one more than the unmodified planner, which covers the extra candidate evaluation of the splice.
MPPI uses the defaults of the planner's code base.

\paragraph{CompDiffuser}
We use the released planners and inverse-dynamics model on OGBench PointMaze-giant-stitch (8 segments per plan) and AntMaze-giant-stitch (9 segments), with 40 composed plans per call (160 where stated), the published pick of the top 5 by overlap error, blended with exponential weights, DDIM sampling with 50 steps, and adaptive replanning (at most 10 replans) within 1,000 (PointMaze) and 2,000 (AntMaze) steps; 100 problems per seed, seeds 0 to 2 (PointMaze) and 0 to 5 (AntMaze).

\paragraph{MPD}
We use the released B-spline planner for a Franka Panda in the warehouse scene (128 waypoints per path, 100 samples per problem, of which the first $N$ are used), with the learned prior alone and with its cost guidance, in the training scene and with the added obstacles of the released environment variant.
Problems are 150 start and goal pairs of the validation set, skipping colliding or too-close pairs.
A path is valid when every waypoint is inside the joint limits and every straight segment is collision-free at 9 evenly spaced points.
The splice graph connects each waypoint to its 16 nearest waypoints of other samples within the tolerance (1, 3 or 10 typical steps, where a typical step is the 90th percentile of the samples' per-step joint displacement).
The share of individual samples that pass the check is 14.9\% and 41.5\% for the prior with and without the added obstacles, and 46.2\% and 76.0\% with guidance.

\paragraph{Hardware}
Closed-loop evaluations ran on NVIDIA H100, A100 and L40S GPUs, so a method and the unmodified model did not always run on the same GPU type. All timings (\cref{app:compute}) come from one A100.

\section{Methods compared}
\label{app:methods}
This appendix defines every method that appears in the result tables, grouped by the model it runs on.
\paragraph{VLA}
All methods except the unmodified policy draw $M$ chunks from independent noise and execute the first $h$ actions of the selected chunk.
\emph{Unmodified policy}: the policy's own chunk.
\emph{Mean of $M$}: the element-wise mean of the $M$ chunks.
\emph{Random one of 4}: one of the four samples, a control for the cost of drawing four.
\emph{Best of $M$, progress}: the sample with the largest progress over the executed horizon, the objective of DP restricted to whole samples.
\emph{Best of $M$, time}: the sample that reaches the target progress $\rho^\star$ in the fewest actions, the objective of BFS restricted to whole samples (ties broken by progress).
\emph{BID}: Bidirectional Decoding~\citep{liu2025bid}, which picks the sample that minimizes a backward coherence loss to the previous chunk plus a forward contrast loss to the other samples; we use no weak policy, so the negative set is empty.
\emph{Synchronous RTC}: real-time chunking~\citep{black2025rtc} with zero inference delay, which guides the sampler toward the unexecuted remainder of the previous chunk.
\emph{DP} and \emph{BFS}: \cref{alg:search} without smoothing; \emph{+ smooth $\mu$}: followed by the smoothing operator with weight $\mu$.
\emph{PTS-style speed-up}: \cref{app:setup}; composed methods splice first.

The rows marked $^\dagger$ in \cref{tab:vla} draw their samples with one model call each.
\emph{Mean with seam splices}: the element-wise mean of the samples and of every chunk obtained from them by one splice whose poses match within one typical action and whose gripper is in the same state at both actions, with the gap folded into the seam action (\cref{sec:algebra}).

\paragraph{World-model planner}
\emph{Unmodified planner}: CEM, executing the mean of its final elites.
\emph{Best candidate}: the final elite with the lowest planner score.
\emph{Splice, random switches}: a plan that switches from its current elite to a uniformly drawn elite with probability 0.5 at every step, re-scored like every recombined plan.
\emph{Splice, planner's score}: \cref{eq:viterbi} with the planner's own score as node cost; \emph{DP} and \emph{BFS}: the same with the progress and time node costs of \cref{sec:planners}.
\emph{CEM, compute-matched iterations}: CEM with one extra iteration, which covers the splice's extra candidate evaluation.
\emph{MPPI}~\citep{williams2016mppi}: the alternative optimizer of the planner's code base, with its default settings.

\paragraph{Diffusion planners}
\emph{Published pick}: CompDiffuser's own selection, which ranks the $N$ composed plans by overlap error and blends the best 5.
\emph{Random one of the top plans}: CompDiffuser's own random-selection control.
\emph{Splice, planner's score}: \cref{alg:planners} over the segments of all $N$ plans; \emph{top-ranked plans only}: the same over the segments of the 5 best-ranked plans.
\emph{MPD, best of $N$}: the shortest sample inside the joint limits and collision-free on a dense interpolation; \emph{splice of $N$}: \cref{alg:planners}, judged by the same check.

\section{Algorithms}
\label{app:algorithms}
\Cref{alg:graph} builds the splice graph of \cref{sec:algebra} from the $M$ sampled chunks of one call, and \cref{alg:search} selects a recombination by time (BFS) or by progress (DP) and smooths it (\cref{eq:smooth}).
\Cref{alg:planners} gives the splices of the three planners (\cref{sec:planners}).
All searches are exact.

\input{figures/fig_graph}

\begin{algorithm}[h]
\caption{Splice graph of $M$ chunks}
\label{alg:graph}
\begin{algorithmic}[1]
\Require $M$ chunks; velocity factor $\nu$; gripper window $w$
\State $P_i[t],R_i[t]\gets$ cumulative sums of the position and orientation displacements (\cref{eq:paths})
\State $\tau_P,\tau_R\gets$ 90th percentiles of all per-action norms
\State $c_P,c_R\gets$ largest of all per-action norms
\State $E\gets$ step edges $\{(i,t)\to(i,t{+}1)\}$
\For{all node pairs $(i,p)$, $(j,q)$ with $i\neq j$, $q<K$}
  \State $\Delta_P\gets P_j[q]-P_i[p]$, $\Delta_R\gets R_j[q]-R_i[p]$
  \If{$\|\Delta_P\|<\tau_P$, $\|\Delta_R\|<\tau_R$, $\|\delta p_{i,p}-\delta p_{j,q}\|<\nu\tau_P$,
  \Statex \hspace{\algorithmicindent} same gripper state, constant within $w$ actions of $p$, $q$,
  \Statex \hspace{\algorithmicindent} $\|\delta p_{j,q+1}+\Delta_P\|\le c_P$, $\|\delta r_{j,q+1}+\Delta_R\|\le c_R$}
    \State add seam edge $(i,p)\to(j,q{+}1)$, action $a_{j,q+1}{+}\Delta$
  \EndIf
\EndFor
\State \Return nodes $(i,t)$ and edges $E$, each executing one action
\end{algorithmic}
\end{algorithm}

\begin{algorithm}[h]
\caption{Time (BFS) and progress (DP) splices, smoothed}
\label{alg:search}
\begin{algorithmic}[1]
\Require splice graph; horizon $h$; smoothing weight $\mu$
\State $u\gets$ unit vector along $\frac{1}{M}\sum_i P_i[h]$
\State $\rho(i,t)\gets u^\top P_i[t]$ \Comment{progress of a node}
\If{time}
  \State $\rho^\star\gets\frac{1}{M}\sum_i u^\top P_i[K]$
  \State breadth-first search from the start nodes $(i,1)$ to the first node with $\rho\ge\rho^\star$
  \State chunk $\gets$ actions along the path, continued along the sample it ends on; sample 1 if no node is reached
\Else \Comment{progress}
  \State $S_1(i,1)\gets u^\top\delta p_{i,1}$
  \For{$t=2,\dots,h$}
    \State $S_t(v)\gets\max_{e=(x\to v)\in E}\ S_{t-1}(x)+u^\top\delta p_e$
  \EndFor
  \State chunk $\gets$ actions along the back-pointers of $\arg\max_v S_h(v)$, continued along the last sample
\EndIf
\State $Q\gets(I+\mu D_2^\top D_2)^{-1}P$ for the position and orientation paths of the chunk; actions $\gets$ differences of $Q$
\State \Return the chunk
\end{algorithmic}
\end{algorithm}

\begin{algorithm}[h]
\caption{Splicing a planner's candidates}
\label{alg:planners}
\begin{algorithmic}[1]
\Statex \textbf{CEM over a world model} (\cref{eq:viterbi}): elites $k=1..J$ with rollouts $e_k[t]$ and costs $c(k,t)$
\State $V_1(k)\gets c(k,1)$
\For{$t=2,\dots,T$}
  \State $V_t(k)\gets c(k,t)+\min_{j}\big[V_{t-1}(j)+\lambda\, m_t(j,k)\big]$
\EndFor
\State plan $\gets$ back-pointers of $\arg\min_k V_T(k)$; re-score it on a rollout; execute the cheapest of it and the elites
\Statex \textbf{CompDiffuser}: $N$ plans of $S$ stages; segment $x_{n,s}$; overlap error $o(x,y)$ of consecutive segments
\State $W_1(n)\gets0$
\State $W_s(n)\gets\min_{n'}\big[W_{s-1}(n')+o(x_{n',s-1},x_{n,s})\big]$, $s{=}2..S$
\State plan $\gets$ back-pointers of $\arg\min_n W_S(n)$, blended by CompDiffuser's blender
\Statex \textbf{MPD}: $N$ joint-space paths with a shared start and goal
\State nodes: collision-free waypoints inside the joint limits; edges: consecutive waypoints of a sample, and pairs of waypoints of different samples closer than the tolerance; keep an edge only if its straight segment is collision-free on a dense interpolation
\State \Return the shortest start-to-goal path by Dijkstra's algorithm on joint-space length
\end{algorithmic}
\end{algorithm}

\section{Compute}
\label{app:compute}
We time each method's decision with the exact configuration of its evaluation, on one real observation of the task, after three warm-up decisions and with GPU synchronization around every call; \cref{tab:vla,tab:composition} report the median.
Sampling the $M$ chunks in one batch makes $M{=}4$ almost free, so splicing costs what its search and smoothing add: 11 to 39\,ms per decision over the policy, and 43 to 71\,ms less than the best of 16 samples.
The rows marked $^\dagger$ cost 3.5 to 6.8 times the policy because their implementation calls the model once per sample; batched sampling of the same $M$ costs 1.02 to 1.05 times.
Synchronous RTC costs 2.45 times the policy, because its guidance differentiates through the action expert at every denoising step.
For the smoothed splices, one decision in ten takes about twice the median, which we have not yet traced.
On CompDiffuser, selecting the splice takes 2 to 27\,ms per planning call, a small fraction of the sampling time.

\section{Additional maze examples}
\label{app:maze}
\cref{fig:maze-app} presents several additional examples from the PointMaze-giant benchmark in which splicing wins over CompDiffuser's top ranked plan.
\input{figures/fig_maze_appendix}

\section{LLM Usage Statement}
\label{app:llm-usage}

Large Language Models (LLMs) were used in a limited and supportive capacity during the preparation of this work.
Specifically, LLMs assisted with coding tasks, code refinement, organization of the authors' research notes, language editing of the manuscript (phrasing, clarity, grammar), and as a complementary tool for identifying relevant prior work alongside the authors' conventional literature review.

LLMs were not used for core scientific contributions. All research ideas, problem formulation, theoretical development, experimental design, and result interpretation were conceived and carried out independently by the authors. Any literature surfaced by LLMs was independently verified by the authors through the original sources before being considered or cited.

The authors take full responsibility for this paper's content, including all technical claims, analyses, and conclusions.

\section{Ethics Statement}
\label{app:ethics}
This work trains no models and collects no data. It changes only how pretrained policies and planners select their outputs at inference time, and it is evaluated in simulation on public benchmarks. It raises no ethical considerations beyond those inherited from the models and benchmarks it uses.

%% file: figures/fig_graph.tex
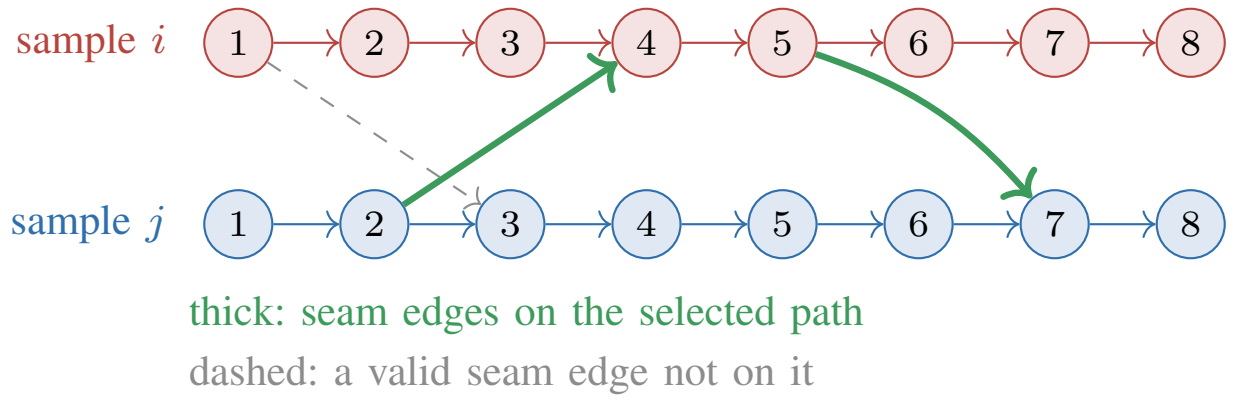
\begin{figure}[h]
\centering
\begin{tikzpicture}[every node/.style={font=\scriptsize}]
  \foreach \t in {1,...,8} {
    \node[circle, draw=cD, fill=cD!15, minimum size=4.5mm, inner sep=0pt] (a\t) at (0.9*\t, 1.2) {$\t$};
    \node[circle, draw=cA, fill=cA!15, minimum size=4.5mm, inner sep=0pt] (b\t) at (0.9*\t, 0) {$\t$};
  }
  \foreach \t [evaluate=\t as \n using int(\t+1)] in {1,...,7} {
    \draw[->, cD] (a\t) -- (a\n);
    \draw[->, cA] (b\t) -- (b\n);
  }
  \draw[->, cC, very thick] (b2) -- (a4);
  \draw[->, cC, very thick] (a5) to[bend left=15] (b7);
  \draw[->, cG, dashed] (a1) -- (b3);
  \node[cD, anchor=east, font=\footnotesize] at (0.55,1.2) {sample $i$};
  \node[cA, anchor=east, font=\footnotesize] at (0.55,0) {sample $j$};
  \node[cC, anchor=north west, font=\footnotesize] at (0.45,-0.35) {thick: seam edges on the selected path};
  \node[cG, anchor=north west, font=\footnotesize] at (0.45,-0.75) {dashed: a valid seam edge not on it};
\end{tikzpicture}
\caption{The splice graph of two samples. Node $t$ of a sample stands for the pose its action $t$ reaches. Step edges follow a sample; a seam edge $(i,p)\to(j,q{+}1)$ of a valid splice jumps to the action after $q$ of the other sample and executes the seam action. A recombination is a path from a start node, and its number of actions is its number of nodes.}
\label{fig:graph}
\end{figure}

%% file: figures/fig_maze_appendix.tex
\begin{figure*}[p]
\centering
\includegraphics[width=0.8\textwidth]{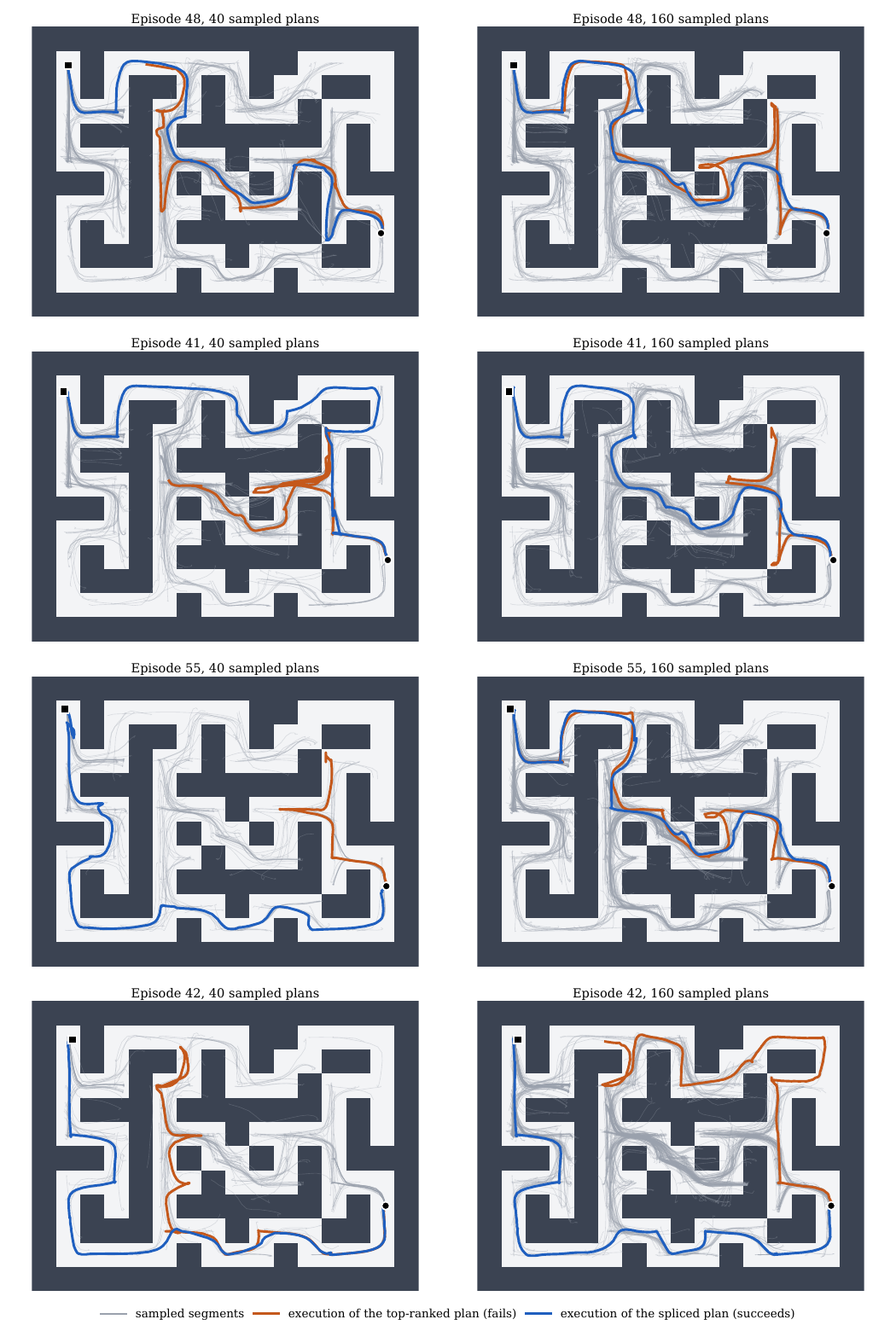}
\caption{Four giant-maze problems with 40 (left) and 160 (right) sampled plans, drawn as in \cref{fig:maze}. In each, CompDiffuser's top-ranked plan fails at both sizes and the splice under the planner's own score succeeds at both sizes. Sampling four times as many plans does not rescue the top-ranked plan on these problems, while splicing the 40 samples already does.}
\label{fig:maze-app}
\end{figure*}